\documentclass[]{article}

\usepackage{arxiv}

\usepackage[utf8]{inputenc} 
\usepackage[T1]{fontenc}    

\usepackage{amsfonts}       
\usepackage{nicefrac}       
\usepackage{lipsum}		

\usepackage[square,sort,comma,numbers]{natbib}

\usepackage{doi}

\usepackage[onehalfspacing]{setspace}

\usepackage{booktabs}
\usepackage{tabularray}
\usepackage{tabularx}
\usepackage{siunitx} 
\usepackage{arydshln}

\usepackage{nicematrix}

\usepackage{graphicx}

\usepackage{hyperref}
\usepackage{url}
\usepackage{subfig}
\usepackage{caption}
\usepackage{subcaption}
\usepackage{float}
\usepackage{amsmath}
\usepackage{hyperref}

\usepackage{authblk}

\RequirePackage{amsthm}

\usepackage{graphicx}%
\usepackage{multirow}%
\usepackage{amsmath,amssymb,amsfonts}%

\usepackage{mathrsfs}%
\usepackage[title]{appendix}%

\usepackage{textcomp}%
\usepackage{manyfoot}%
\usepackage{booktabs}%
\usepackage{algorithm}%
\usepackage{algorithmicx}%
\usepackage{algpseudocode}%
\usepackage{listings}%

\usepackage{lmodern}
\usepackage{anyfontsize}

\usepackage[utf8]{inputenc}
\usepackage[english]{babel}
\usepackage[dvipsnames,svgnames,x11names]{xcolor}

\usepackage{changes}
\makeatletter
\AddToHook{cmd/added/before}{\def\Changes@AuthorColor{Green}}
\AddToHook{cmd/deleted/before}{\def\Changes@AuthorColor{red}}

\usepackage{newtxtext,newtxmath}

\author[1]{Zahra Sadeghi\thanks{Corresponding author: zahra.sadeghi@dal.ca}}
\author[1]{Gabriel Spadon}
\author[1]{Evangelos Milios}

\affil[1]{Faculty of Computer Science, Dalhousie University, Canada}

\date{}  

\begin{document}

\title{Representation Regularization and Human Alignment in Embedding-Based Text Evaluation}

\maketitle

\begin{abstract}
Embedding-based text evaluation metrics rely on contextual representations to assess semantic similarity, yet the influence of representation regularization on their alignment with human judgments remains insufficiently understood. This study investigates whether modifying BERT encoder training through different regularization strategies can improve human-aligned summary evaluation. Building on BERTScore, we incorporate regularization terms targeting embedding sparsity, embedding magnitude, and attention statistics, and use the resulting representations to compute evaluation scores. We evaluate the resulting models on two text-generation tasks: summarization and story generation, examining correlations with human judgments across relevance,
coherence, and overall quality. The results reveal a task-dependent
relationship between representation regularization and human
alignment. Sparsity-oriented methods achieve consistently strong correlations across evaluation criteria on summarization, while attention-oriented methods perform best 
on story generation. These findings suggest that selective embedding
representations are particularly beneficial for reference-based
summarization evaluation, whereas attention regularization can be
more effective in prompt-based story generation evaluation. Overall, the results demonstrate that representation regularization is not merely an optimization choice but an important factor influencing the behavior and human alignment of embedding-based evaluation metrics. They further suggest that human judgments may rely on semantic representations shaped by different textual properties depending on the evaluation task. Consequently, the choice of contextual embedding representation should account for the characteristics and requirements of the text-generation task rather than rely on a single representation objective.

\end{abstract}

\section{Introduction}

The rapid advancement of natural language generation (NLG) systems has
increased the need for reliable and meaningful evaluation of generated
text. Although modern language models can produce fluent and sophisticated
content, assessing whether their outputs are relevant, coherent,
informative, and faithful remains challenging. Reliable evaluation is
essential for comparing generative systems, guiding model development,
and understanding their strengths and limitations.

Automatic text evaluation methods range from surface-form metrics to
model-based approaches. Traditional metrics, such as BLEU and ROUGE,
primarily measure lexical overlap between generated outputs and human-written
references. More recent methods use pretrained neural models to capture
semantic relationships beyond exact word matching. These include
embedding-based metrics, which compare learned representations of generated
and reference texts, and large language model (LLM)-based evaluators, which
directly assess text quality using their learned linguistic and semantic
capabilities. Depending on the evaluation setting, these methods may use
reference texts or assess generated outputs without explicit references.

Despite these advances, text evaluation remains difficult because text
quality is multidimensional and human judgments can vary across criteria
and annotators. Human evaluations commonly assess properties such as
relevance, coherence, fluency, informativeness, and factuality. The
effectiveness of automatic metrics is therefore often measured by their
statistical agreement with human judgments, using measures such as Pearson
correlation, Spearman correlation, and Kendall's $\tau$. Much of the
existing research focuses on improving this output-level agreement by
developing evaluation methods whose scores more closely reflect human
ratings.

However, agreement between automatic scores and human ratings does not
necessarily reveal how an evaluation method represents and distinguishes
semantic information. Different methods may achieve similar correlations
with human judgments while relying on different representation structures
and scoring mechanisms. This motivates examining not only the final
evaluation scores but also the properties of the representations from
which those scores are derived. In particular, we ask whether modifying
these representations during model training can improve the alignment
of embedding-based evaluation with human judgments.

The structure of learned representations is particularly relevant to
embedding-based text evaluation, where relationships between contextual
token embeddings directly influence similarity scores. However, the
properties of these representations are often treated as fixed
characteristics inherited from pretrained language models, rather than
as factors that can be deliberately modified during training. Different
representation properties, including embedding magnitude, sparsity,
distribution, and attention patterns, may influence how semantic
information is encoded and compared. Regularization provides a means
of modifying these properties during model training, potentially
changing the behavior of embedding-based evaluation metrics. However,
how different forms of representation regularization affect the
alignment of these metrics with human judgments remains insufficiently
understood.

Recent work provides additional motivation for investigating the
relationship between representation structure and human judgments.
Shani et al.~\cite{shani2025tokens} report differences in the compression
of conceptual information in human and language-model representations,
with human representations retaining richer information than those of
large language models. These findings suggest that the organization
and distribution of information in language-model representations may
differ from those in human conceptual representations. Such differences
are relevant to human-aligned evaluation and motivate investigating
whether modifying representation properties can influence how well
embedding-based metrics reflect human judgments.

Research on biological and computational representations offers
complementary perspectives on how information can be organized and
encoded. Classical sparse coding demonstrated that complex inputs can
be represented using relatively few active components within a
high-dimensional space~\cite{olshausen1996emergence,olshausen1997sparse}.
Neuroimaging research has shown that semantic information is distributed
across broad regions of the human brain~\cite{huth2016natural}, while
neural recordings have provided evidence of sparse concept-level coding
in the human medial temporal lobe~\cite{quian2012concept}. Together,
these findings illustrate that information representation can involve
different forms of organization, distribution, and selectivity. Although
biological representations and Transformer embeddings differ in their
mechanisms and organization, these studies provide broader motivation
for investigating how representation structure influences the encoding
and comparison of semantic information.

Previous work has shown that the geometry of learned representations,
including anisotropy and the presence of dominant directions, can
influence semantic similarity estimates. Approaches such as removing
dominant principal components and whitening embedding spaces have
been shown to improve the quality of semantic representations
\cite{mu2018all, su2021whitening, haemmerl2023exploring,
rajaee2021cluster}. In a related direction, sparse autoencoders have
been used to decompose dense language-model activations and text
embeddings into more selective and interpretable features
\cite{cunningham2024sparse, oneill2024disentangling}. These approaches
demonstrate that representation structure can be modified to support
different objectives. However, their primary focus has generally been
geometric post-processing, feature discovery, interpretability, or
semantic search, rather than the alignment of embedding-based text
evaluation with human judgments. In particular, less is known about
how different regularization mechanisms applied during encoder training
affect the representations used by evaluation metrics and their
agreement with human judgments. Understanding this relationship is
important because regularization methods may influence different
aspects of representation structure and may therefore have different
effects depending on the evaluation task and criteria.
In this work, we investigate representation regularization as a training-time intervention for BERTScore-based text evaluation. We examine how different regularization strategies affect the representations learned by a BERT encoder and the evaluation scores derived from them. The investigated methods target different properties of embedding magnitudes and attention distributions, including sparsity-oriented and other statistical regularization strategies. We evaluate the resulting representations using BERTScore and examine their agreement with human judgments across two datasets: SummEval, which evaluates generated summaries against their source documents, and HANNA, which evaluates generated stories given short prompts. This comparison allows us to investigate whether the effects of representation regularization are consistent across evaluation criteria and different text-generation settings.

Based on this motivation, we investigate the following research
questions:

\begin{enumerate}
    \item \textbf{How are the properties of contextual embedding representations learned by language models related to the alignment between embedding-based evaluation scores and human judgments?}

    \item \textbf{How do different representation regularization strategies influence this alignment across evaluation criteria and text-generation tasks?}
\end{enumerate}

To address these questions, we investigate the effects of different
training-time regularization strategies on BERT representations and
their use in BERTScore. Our experiments examine regularization
approaches targeting embedding magnitudes and sparsity, as well as
attention distributions. We compare the resulting models with a
baseline encoder under a consistent architecture and training setup,
allowing us to examine how different regularization mechanisms affect
representation properties and evaluation performance.

This study makes three contributions. First, it provides an empirical
investigation of the relationship between contextual embedding
representations and the alignment of embedding-based evaluation
metrics with human judgments. Second, it compares multiple
training-time regularization strategies targeting embedding and
attention properties, examining how their effects vary across
evaluation criteria and text-generation tasks. Third, it evaluates
the resulting BERTScore variants on two datasets, SummEval and HANNA,
using human-judgment correlations alongside analyses of BERTScore
precision, recall, F1, and embedding-space distances. These complementary
analyses provide insight into how representation regularization
influences token-level semantic matching and human-judgment alignment.

The remainder of this paper is organized as follows. Section~2 reviews
related work on embedding-based text evaluation, representation
regularization, and sparse representations. Section~3 describes the
proposed methodology, including the regularization strategies and
experimental setup. Section~4 presents and discusses the experimental
results. Finally, Section~5 summarizes the findings and outlines
directions for future work.

\section{Related Work}

\subsection{Representation Geometry of Transformer Embeddings}

The geometry of pretrained Transformer representations can substantially
affect their effectiveness for semantic comparison. Ethayarajh
\cite{ethayarajh2019contextual} showed that contextualized representations
from BERT, ELMo, and GPT-2 are anisotropic across model layers, indicating
that they do not occupy the embedding space uniformly. The study also
found that representations become more context-specific in upper layers,
highlighting the importance of representation structure in pretrained
language models.

Several studies have investigated the relationship between representation properties and semantic similarity. Mu and Viswanath~\cite{mu2018allbutthetop} showed that removing the common mean and dominant directions from word representations improves performance on semantic similarity and related tasks. Subsequent work examined the geometric properties of contextualized representations. Ethayarajh~\cite{ethayarajh2019contextual} demonstrated that contextualized representations produced by BERT, ELMo, and GPT-2 exhibit anisotropic distributions across model layers, with the degree of contextual specificity varying between layers. Li et al.~\cite{li2020sentence} further showed that the anisotropic geometry of BERT sentence embeddings can limit semantic similarity performance and demonstrated that transforming these representations into a smoother, more isotropic space can improve results. More directly related to embedding-based evaluation, Zhou et al.~\cite{zhou2022cosine} found that cosine similarity between contextualized BERT embeddings, as used in metrics such as BERTScore, can underestimate human-perceived semantic similarity. They associated this discrepancy with differences in the representational geometry of embeddings. Similarly, Hämmerl et al.~\cite{haemmerl2023exploring} investigated the relationship between anisotropy, outlier dimensions, and cross-lingual semantic sentence similarity, showing that fine-tuning and transformations of the embedding space can influence performance. Collectively, these studies indicate that the geometric properties of learned representations are relevant to semantic similarity and can influence the behavior of embedding-based evaluation methods. A complementary question
is whether modifying representations during encoder training can improve
their usefulness for human-aligned text evaluation.

\subsection{Sparse Representation Learning}

Sparse representation learning aims to encode information using a
relatively small number of active components within a high-dimensional
representation space. Rather than distributing information uniformly
across all dimensions, sparse representations rely on a more selective
pattern of activation. Classical sparse coding demonstrated that
complex natural signals can be represented through combinations of a
limited number of basis functions, providing a foundation for studying
selective and distributed representations
\cite{olshausen1996emergence,olshausen1997sparse}. Although these
approaches were initially developed for signal processing, the
underlying principles have also motivated research into the structure
and organization of learned representations in neural networks.

More recently, sparse autoencoders (SAEs) have been used to investigate
the internal representations of large language models. These methods
decompose dense model activations into a larger set of features,
encouraging only a subset of these features to be active for a given
input. Cunningham et al.~\cite{cunningham2023sparse} demonstrated
that sparse autoencoders can recover interpretable features from
language-model activations, providing a means of examining how
information is represented within neural networks. Related work has
extended sparse representation learning to text embeddings.
O'Neill et al.~\cite{oneill2024disentangling} applied sparse
autoencoders to dense embeddings of scientific abstracts, showing
that sparse features can retain semantic information while providing
more interpretable representations. They also investigated the use
of these features for semantic search. Furthermore,
Gao et al.~\cite{gao2025scaling} studied the relationship between
sparsity, reconstruction quality, and feature quality in sparse
autoencoders and introduced $k$-sparse autoencoders, which explicitly
control the number of active features. These studies demonstrate the potential of sparse representations
for feature discovery, interpretability, and semantic information
retrieval. However, sparse autoencoders generally operate on
activations obtained from an existing pretrained model, learning
a separate feature representation from those activations. An
alternative is to introduce sparsity-oriented constraints directly
into the encoder's training objective. In this setting, regularization
terms influence the magnitude and distribution of the learned
representations during training, rather than decomposing pretrained
activations into a separate set of features. This distinction is
important when studying embedding-based evaluation metrics, since
the regularization directly affects the contextual embeddings used
to calculate similarity scores.

Despite growing interest in sparse representations, their
implications for embedding-based text evaluation remain insufficiently
understood. Improvements in feature interpretability, reconstruction
quality, or semantic search do not necessarily translate into better
agreement between automatic evaluation metrics and human judgments.
Our work investigates this relationship by incorporating
sparsity-oriented regularization into BERT encoder training and
examining its effects on BERTScore across different text-generation
tasks.

\subsection{Attention-Based Regularization}

Self-attention is a central component of Transformer architectures, allowing each token representation to incorporate information from other tokens in the input sequence~\cite{vaswani2017attention}. Through attention weights, the model determines how information from different positions contributes to the contextual representation of each token. Consequently, attention distributions influence how contextual information is aggregated and how token representations are formed. In BERT, attention patterns vary across tokens, heads, and layers, reflecting different patterns of information aggregation within the model~\cite{clark2019bert}.
The properties of attention distributions have motivated research into attention analysis and regularization. Attention weights can be examined in terms of their magnitude, variability, and concentration. For example, entropy provides a measure of how attention is distributed across input positions: lower entropy corresponds to more concentrated distributions, whereas higher entropy indicates that attention is distributed across a larger number of positions~\cite{clark2019bert,attanasio2022entropy}. Other statistical properties, such as the mean and variance of attention weights, provide complementary descriptions of their distribution. These properties offer different ways to characterize attention behavior and can be incorporated into training objectives as regularization terms. For example, Attanasio et al.~\cite{attanasio2022entropy} introduced entropy-based attention regularization to encourage BERT to distribute attention across a broader context.

Attention regularization provides a means of influencing how Transformers distribute attention during training. Rather than directly constraining the magnitude or sparsity of token embeddings, these methods impose constraints on attention-related quantities. Such constraints may influence the information aggregated from different positions and, consequently, the contextual representations produced by the encoder. Previous work has shown that attention entropy can be related to both contextualization and training stability, although the effects depend on the model and training setting~\cite{attanasio2022entropy,zhai2023stabilizing}. However, the relationship between attention statistics and the quality of contextual embeddings is not straightforward. More concentrated attention does not necessarily imply better semantic representations, just as more distributed attention does not necessarily indicate that a model captures more relevant information.
Although attention mechanisms have been extensively studied in
Transformer models, their regularization as a means of influencing
embedding-based evaluation remains less explored. In particular,
it is not clear whether modifying attention statistics during
encoder training improves the agreement between embedding-based
similarity scores and human judgments, or whether the effects depend
on the evaluation criteria and text-generation task. We investigate
this question by incorporating regularization terms targeting
attention mean, entropy, variance, and magnitude into BERT training
and evaluating the resulting representations through BERTScore.

\subsection{Embedding-Based Text Evaluation}

Embedding-based evaluation metrics assess generated text by
comparing contextual representations rather than relying exclusively
on exact lexical overlap. BERTScore is an example of this approach:
it uses contextual token embeddings from pretrained language models
to measure semantic similarity between a candidate text and a
reference text \cite{zhang2020bertscore}. For each token, BERTScore
identifies the most similar token in the other text using cosine
similarity. 
By using contextual embeddings, BERTScore can capture semantic
similarities that may not be reflected by exact word matching.
However, its performance depends on the quality and properties
of the underlying representations. Since token-level similarity
is calculated directly from contextual embeddings, changes in
embedding magnitude, distribution, or contextual information may
affect the resulting scores. This makes the representation-learning
process an important consideration when investigating the behavior
of embedding-based evaluation metrics.

Several studies have examined the relationship between automatic evaluation metrics and human judgments, highlighting the challenges of reliably assessing generated text across different tasks and evaluation criteria~\cite{sai2021perturbation,chhun2022human,ernst2023reexamining}. These studies have reported that metric–human agreement varies across generation tasks and evaluation criteria, and that no single metric consistently captures the different dimensions of generated-text quality. 
Human judgments may reflect multiple aspects of text quality, including relevance and coherence
which are not necessarily captured equally by a single similarity measure. Consequently, evaluating an embedding-based metric requires examining not only its similarity scores but also how consistently those scores correlate with human assessments.

Despite the use of contextual embeddings in semantic evaluation,
the effect of modifying their properties during encoder training
has received comparatively less attention. In particular, it remains
unclear how different forms of representation regularization affect
BERTScore and its alignment with human judgments. This study
addresses this gap by comparing regularization  targeting
embedding sparsity, embedding magnitude, and attention statistics.
The resulting models are evaluated on SummEval, a reference-based
summarization dataset, and HANNA, a prompt-based story-generation
dataset. We examine BERTScore precision, recall, and F1, alongside
correlations with human judgments of relevance, coherence, and
overall quality.

\section{Method}
\subsection{Regularized Embedding-Based Evaluation}

The core idea of our approach is to investigate whether regularizing the
training of a BERT encoder can improve the alignment of embedding-based
summary evaluation metrics with human judgments. Building on the BERTScore
framework~\cite{zhang2020bertscore}, we use contextualized token embeddings
to evaluate the similarity between candidate and reference summaries, while
modifying the encoder's training objective through additional regularization
terms.

Unlike standard BERTScore, which uses a pretrained BERT encoder to obtain
contextualized token embeddings, our approach incorporates regularization
directly into the encoder's training process. We investigate multiple
regularization strategies that target embedding sparsity, embedding
magnitudes, and attention statistics. The resulting encoders provide
representations that are used to compute BERTScore-based evaluation scores.
This design allows us to examine how different regularization mechanisms
affect the learned representations and the resulting agreement with human
judgments, without applying sparsification as a separate post-processing
step.

We use the original BERTScore implementation with a standard pretrained
BERT encoder as our baseline. BERTScore estimates semantic similarity
between candidate and reference summaries by matching their contextualized
token embeddings. Comparing this baseline with scores obtained from
regularized encoders enables us to assess whether modifying the encoder's
training objective improves the alignment of embedding-based evaluation
with human judgments.

Given an input sequence of $n$ tokens, the encoder produces contextualized
token representations
\[
E = [e_1,\ldots,e_n], \qquad e_i \in \mathbb{R}^{d}.
\]
We train the encoder under two conditions. In the standard condition, the
model is trained using the original task objective and serves as the baseline.
In the sparse condition, the training objective is augmented with a regularization term:

\begin{equation}
L = L_{\mathrm{task}} + \lambda R(E),
\end{equation}

where $L_{\mathrm{task}}$ is the task loss, $R(E)$ is a regularization
penalty on the learned embeddings, and $\lambda$ controls the strength of the
regularization.

where $\lambda$ controls the strength of the regularization constraint. When
$\lambda=0$, the model corresponds to the standard training condition and
serves as the baseline.

Rather than considering a single formulation of regularization, we investigate
multiple regularization functions $R_k$. Each regularization method imposes a different constraint on the learned representations, allowing us to investigate how the choice of regularization mechanism affects the alignment of embedding-based evaluation with human judgments.

\subsection{Representation Regularization Methods}
We investigate a range of representation regularization methods that constrain embedding magnitude, encourage sparse activations, or regulate attention patterns. These methods provide complementary mechanisms for modifying the learned representations used by BERTScore.

Let $e_i \in \mathbb{R}^{d}$ denote the contextualized embedding of token $i$
produced by the BERT encoder. For an input sequence containing $n$ tokens,
the resulting representation is

\begin{equation}
E = [e_1,e_2,\ldots,e_n].
\end{equation}

Regularization modifies the training objective by imposing additional
constraints on the solutions learned by the model. In our setting, these
constraints are designed specifically to encourage sparse activation patterns
in the learned embeddings. The resulting representations can therefore differ
from those learned under the standard objective, both in their activation
structure and in the semantic information encoded across embedding
dimensions.
For the proposed method, we train the BERT encoder using a task objective
augmented with a sparsity-inducing regularization term.

To investigate how different regularization strategies affect learned embedding representations, we consider a range of regularizers that impose different constraints on embedding activations or attention statistics while retaining the same underlying BERT architecture and task objective. For the
$k$-th regularization approach, the training objective is defined as

\begin{equation}
\mathcal{L}_{\mathrm{total}}
=
\mathcal{L}_{\mathrm{task}}
+
\lambda R(E),
\end{equation} 
where $\mathcal{L}_{\mathrm{task}}$ is the task-specific loss, $E$ denotes the
learned embedding representations, $R_k(E)$ is the $k$-th representation
regularizer, and $\lambda$ controls the contribution of the regularization
term. We use $\lambda=10^{-6}$ throughout our experiments. By varying
$R_k$, we examine whether the effect of representation regularization on
human-aligned summary evaluation depends on the regularization mechanism.
Rather than relying on a single definition of sparsity, we investigate
multiple regularization strategies that impose different constraints on
embedding activations, embedding magnitude, and attention patterns. This
allows us to examine whether improvements in human-aligned evaluation depend
on how the representations are regularized, rather than solely on the
resulting level of sparsity.

We investigate several representation regularization methods that impose
different constraints on the learned BERT representations. Some methods
directly encourage sparse activations by promoting embedding elements toward
zero, whereas others regulate the overall magnitude or structure of the
representations. We also examine attention-based regularization to determine
whether constraining attention-head behavior affects the resulting embedding
representations and their alignment with human judgments.

\subsubsection{Near-Zero Ratio}

The Near-Zero Ratio quantifies the proportion of embedding elements whose
absolute values fall below a small threshold $\varepsilon$. It is defined as

\begin{equation}
R_{\mathrm{zero}}(E)
=
\frac{1}{N}
\sum_{j=1}^{N}
\mathbf{1}\left(|E_j| < \varepsilon\right),
\label{zero}
\end{equation}

where $N$ is the total number of embedding elements, $E_j$ denotes the
$j$-th embedding element, and $\mathbf{1}(\cdot)$ is the indicator function.
Higher values of $R_{\mathrm{NZ}}$ indicate a larger proportion of
near-zero embedding elements and therefore greater sparsity.

\subsubsection{Sum L1 Regularization}

The L1 sum regularization computes the sum of the absolute values of all embedding elements. It measures the overall magnitude of the embedding regardless of sign. Smaller values indicate that more embedding components are close to zero, while larger values indicate stronger activations. This metric is closely related to the L1-norm and is commonly used as a sparsity regularization term because minimizing it encourages sparse representations.
Given an embedding representation
$E$ containing $N$ elements, the L1 regularization term is defined as
\begin{equation}
R_{\mathrm{Sum\_L1}}(E)
=
\sum_{j=1}^{N} |E_j|,
\label{suml1}
\end{equation}

where $E_j$ denotes the $j$-th embedding element. The regularization term is
added to the task loss according to

\subsubsection{Average L1 Regularization}

The Average L1 regularizer penalizes the mean absolute magnitude of the
embedding elements, encouraging their values toward zero. It is defined as

\begin{equation}
R_{\mathrm{AvgL1}}(E)
=
\frac{1}{N}
\sum_{j=1}^{N}
|E_j|,
\label{avgl1}
\end{equation}

where $N$ is the total number of embedding elements and $E_j$ denotes the
$j$-th embedding element. Minimizing this regularization term reduces the
average magnitude of the embedding elements and can promote sparse
representations. Lower values indicate smaller average activations, whereas
higher values indicate larger average activations.

\subsubsection{Average L2 Regularization}

The Average L2 regularizer penalizes the average Euclidean norm of the
embedding vectors, encouraging their overall magnitudes to decrease. For
$M$ embedding vectors of dimensionality $d$, it is defined as

\begin{equation}
R_{\mathrm{AvgL2}}(E)
=
\frac{1}{M}
\sum_{n=1}^{M}
\left\|
\mathbf{e}^{(n)}
\right\|_2
=
\frac{1}{M}
\sum_{n=1}^{M}
\sqrt{
\sum_{j=1}^{d}
\left(e_j^{(n)}\right)^2
},
\label{avgl2}
\end{equation}

where $\mathbf{e}^{(n)}$ denotes the $n$-th embedding vector and
$e_j^{(n)}$ is its $j$-th element. Minimizing this regularization term encourages embedding vectors toward the origin by reducing their overall magnitude. Compared with L1-based regularization, the L2 norm penalizes
larger-magnitude components more strongly due to its quadratic dependence on
the individual elements.
\subsubsection{Sum L2 Regularization}

The Sum L2 regularizer penalizes the total Euclidean magnitude of the
embedding vectors. For $M$ embedding vectors of dimensionality $d$, it is
defined as

\begin{equation}
R_{\mathrm{SumL2}}(E)
=
\sum_{n=1}^{M}
\left\|
\mathbf{e}^{(n)}
\right\|_2
=
\sum_{n=1}^{M}
\sqrt{
\sum_{j=1}^{d}
\left(e_j^{(n)}\right)^2
}
\label{suml2}
\end{equation}

Here, $\mathbf{e}^{(n)}$ denotes the $n$-th embedding vector and
$e_j^{(n)}$ denotes its $j$-th element. Minimizing this regularization term
encourages the overall magnitude of the embedding vectors to decrease.
Unlike Average L2 regularization, which normalizes the total magnitude by the
number of embedding vectors, Sum L2 directly penalizes the aggregate
embedding magnitude and therefore scales with $M$.
\subsubsection{Elastic Net}

The Elastic Net regularizer combines L1 and L2 components, providing a trade-off between element-wise sparsity and overall representation magnitude. The L1 component encourages individual embedding elements toward
zero, while the L2 component penalizes the overall magnitude of the embedding
vectors. We evaluate three configurations that vary the relative contribution
of the two components.

For the first two configurations, denoted as \textit{elastic1} and
\textit{elastic2}, the regularization term is defined as

\begin{equation}
R_{\mathrm{elastic}}(E)
=
\alpha
\sum_{j=1}^{N}
|E_j|
+
\beta
\sum_{n=1}^{M}
\left\|
\mathbf{e}^{(n)}
\right\|_2,
\label{elastic1}
\end{equation}

where $\alpha$ and $\beta$ control the contributions of the L1 and L2
components, respectively. The \textit{elastic1} configuration uses
$\alpha=0.01$ and $\beta=0.1$, giving greater weight to the L2 component,
whereas \textit{elastic2} uses $\alpha=0.1$ and $\beta=0.01$, giving greater
weight to the L1 component.

For the third configuration, denoted as \textit{elastic3}, the relative
contributions of the L1 and L2 components are controlled by $\rho$. The
regularization term is defined as

\begin{equation}
R_{\mathrm{elastic3}}(E)
=
\lambda
\left[
\rho
\sum_{j=1}^{N}
|E_j|
+
(1-\rho)
\sum_{n=1}^{M}
\left\|
\mathbf{e}^{(n)}
\right\|_2
\right],
\label{elastic3}
\end{equation}

where $\rho$ determines the relative contribution of the L1 and L2
components. When $\rho=1$, the regularizer consists entirely of the L1
component, whereas $\rho=0$ corresponds entirely to the L2 component.
Intermediate values provide a trade-off between the two forms of
regularization. In our experiments, we set $\lambda=10^{-4}$ and
$\rho=0.3$, the mixing coefficient assigns a weight of \(0.3\) to the L1 component and \(0.7\) to the L2 component.

\subsubsection{Attention Head Variance Regularization}

We further consider a variance-based attention regularizer that constrains
the variability of the mean attention values across attention heads. For
each layer and sample, the mean attention value of each head is first
computed as

\begin{equation}
\bar{A}_{b,h}^{(\ell)}
=
\frac{1}{T^2}
\sum_{i=1}^{T}
\sum_{j=1}^{T}
A_{b,h,i,j}^{(\ell)},
\end{equation}

The variance across attention heads is then defined as

\begin{equation}
V_b^{(\ell)}
=
\frac{1}{H-1}
\sum_{h=1}^{H}
\left(
\bar{A}_{b,h}^{(\ell)}
-
\mu_b^{(\ell)}
\right)^2,
\end{equation}

where

\begin{equation}
\mu_b^{(\ell)}
=
\frac{1}{H}
\sum_{h=1}^{H}
\bar{A}_{b,h}^{(\ell)}.
\end{equation}

The resulting regularization term is

\begin{equation}
R_{\mathrm{AttnVar}}^{(\ell)}
=
\frac{1}{B}
\sum_{b=1}^{B}
V_b^{(\ell)},
\end{equation}

and the contributions across layers are aggregated as

\begin{equation}
R_{\mathrm{AttVar}}
=
\sum_{\ell=1}^{L}
R_{\mathrm{AttnVar}}^{(\ell)},
\label{attvar}
\end{equation}

Minimizing this term constrains the variability of the mean attention
statistic across attention heads. Unlike the attention-mean regularizer,
which constrains the mean statistic itself, this regularizer constrains its
dispersion across heads.

\subsubsection{Attention Mean Regularization}

We additionally consider an attention-based regularization strategy that
constrains the mean attention statistic across heads. For each transformer
layer, the mean attention value is first computed for each attention head by
averaging over the token-to-token attention matrix:

\begin{equation}
\bar{A}_{b,h}^{(\ell)}
=
\frac{1}{T^2}
\sum_{i=1}^{T}
\sum_{j=1}^{T}
A_{b,h,i,j}^{(\ell)}.
\end{equation}

The attention-head means are then averaged across heads and samples:

\begin{equation}
R_{\mathrm{AttMean}}^{(\ell)}
=
\frac{1}{B}
\sum_{b=1}^{B}
\left(
\frac{1}{H}
\sum_{h=1}^{H}
\bar{A}_{b,h}^{(\ell)}
\right).
\end{equation}

The layer-specific terms are aggregated across the $L$ transformer layers as

\begin{equation}
R_{\mathrm{AttMean}}
=
\sum_{\ell=1}^{L}
R_{\mathrm{AttMean}}^{(\ell)}.
\label{attmean}
\end{equation}

This regularizer constrains the mean attention statistic and provides an
attention-level alternative to activation-based regularization. Unlike
activation-based sparsity penalties, it operates on the attention patterns
of the transformer rather than directly on the embedding activations.

\subsubsection{Attention L1 Regularization}

We also consider an L1-based regularization strategy applied to the
attention weights. For each transformer layer, the regularization term is
defined as

\begin{equation}
R_{\mathrm{AttL1}}^{(\ell)}
=
\sum_{b=1}^{B}
\sum_{h=1}^{H}
\sum_{i=1}^{T}
\sum_{j=1}^{T}
\left|
A_{b,h,i,j}^{(\ell)}
\right|,
\end{equation}

where $A_{b,h,i,j}^{(\ell)}$ denotes the attention weight from token $i$ to
token $j$ for head $h$ in layer $\ell$ and sample $b$. The layer-specific
penalties are aggregated across the transformer layers:

\begin{equation}
R_{\mathrm{AttL1}}
=
\sum_{\ell=1}^{L}
R_{\mathrm{AttL1}}^{(\ell)}.
\label{attl1}
\end{equation}

This regularizer applies an L1 constraint directly to the attention
weights, providing an attention-level counterpart to L1 regularization of
the embedding activations.

\subsubsection{Attention Mean Entropy Regularization}

We further consider an entropy-based regularization strategy applied to the
mean attention values across attention heads. For each transformer layer,
the mean attention value for each head is first computed as

\begin{equation}
\bar{A}_{b,h}^{(\ell)}
=
\frac{1}{T^2}
\sum_{i=1}^{T}
\sum_{j=1}^{T}
A_{b,h,i,j}^{(\ell)}.
\end{equation}

The entropy of the resulting distribution of mean attention values across
heads is then computed as

\begin{equation}
R_{\mathrm{AttEnt}}^{(\ell)}
=
-\frac{1}{B}
\sum_{b=1}^{B}
\sum_{h=1}^{H}
\bar{A}_{b,h}^{(\ell)}
\log
\left(
\bar{A}_{b,h}^{(\ell)}+\epsilon
\right),
\end{equation}

where $\epsilon$ is a small constant added for numerical stability. The
regularization terms across layers are aggregated as

\begin{equation}
R_{\mathrm{AttEnt}}
=
\sum_{\ell=1}^{L}
R_{\mathrm{AttEnt}}^{(\ell)}.
\label{attent}
\end{equation}

Minimizing this term constrains the entropy of the mean attention values
across heads, providing an entropy-based alternative to the mean- and
variance-based attention regularizers.

\subsection{Datasets}

To evaluate the proposed embedding-based metrics against human judgments across different natural language generation tasks, we use two established human-annotated benchmarks: SummEval for text summarization and HANNA for story generation. The two datasets provide complementary evaluation settings: SummEval focuses on the quality of generated summaries relative to source news articles, whereas HANNA evaluates open-ended story generation across multiple subjective dimensions. Both datasets provide human ratings that allow us to assess the extent to which the proposed metrics align with human judgments.

\textbf{SummEval}~\cite{fabbri2021summeval} is a human-annotated benchmark for evaluating automatic summarization systems. It is constructed from 100 source articles from the CNN/DailyMail corpus, with 16 generated summaries for each source article, resulting in 1,600 source--summary pairs. The summaries are produced by a collection of extractive and abstractive summarization systems, providing variation in summary quality and generation characteristics.

Each generated summary is evaluated by three expert annotators on four dimensions: coherence, consistency, fluency, and relevance. Human judgments are collected using a 5-point Likert scale, with scores ranging from 1 to 5, where higher scores indicate better performance on the corresponding criterion. The final human score for each criterion is obtained by aggregating the ratings from the expert annotators. The four dimensions capture complementary aspects of summary quality: coherence measures the logical organization and readability of the summary; consistency assesses whether the summary is factually supported by the source document; fluency evaluates linguistic well-formedness; and relevance measures the extent to which the summary captures information relevant to the source.

In addition to the generated summaries and their human evaluations, SummEval provides human-written reference summaries associated with the source articles. Thus, the benchmark supports both reference-based evaluation, in which a generated summary can be compared with human references, and human-alignment evaluation, in which an automatic metric is evaluated according to its correlation with human judgments. This latter setting is particularly relevant to our study, as our objective is to determine whether the proposed embedding-based scores better reflect human assessments of generated text.

\textbf{HANNA}~\cite{chhun2022hanna} is a human-annotated benchmark designed for the evaluation of automatic story generation (ASG). It contains 1,056 generated stories based on 96 prompts drawn from the WritingPrompts dataset. For each prompt, the benchmark includes stories generated by 10 automatic story-generation systems, together with a human-written story, yielding 11 stories per prompt.

Each generated story is evaluated by three human raters across six criteria: Relevance, Coherence, Empathy, Surprise, Engagement, and Complexity. Each criterion is rated on a 5-point Likert scale, resulting in \(1{,}056 \times 3 \times 6 = 19{,}008\) individual human annotations. The six criteria capture different aspects of story quality. Relevance measures how well the story corresponds to its prompt; coherence concerns the extent to which the story forms a logically consistent narrative; empathy reflects how effectively the story conveys or elicits understanding of characters' emotions; surprise captures the unexpectedness of the narrative; engagement reflects the extent to which the story holds the reader's interest; and complexity captures the elaborateness of the generated narrative. The criteria were designed to provide a broader and more comprehensive assessment of story quality than conventional surface-level evaluation measures.

The human ratings in HANNA provide a particularly useful test for embedding-based evaluation because story generation is substantially more open-ended than summarization. Unlike SummEval, where generated text is constrained by a source document and evaluated partly in terms of source-related properties such as consistency and relevance, HANNA evaluates generated stories according to multiple subjective and narrative qualities. Consequently, evaluating metric--human correlations on both benchmarks allows us to examine whether improvements in the learned embedding space extend across different generation tasks and different dimensions of human judgment.
Following training, we use the learned BERT encoders to construct
BERTScore-based evaluation metrics. Specifically, contextualized embeddings
generated by the baseline BERT encoder and by each regularized encoder are
used to compute BERTScore between candidate and reference summaries. We then
evaluate the alignment of the resulting scores with human judgments on the two
benchmarks.

\subsection{Results \& Discussion}
 
All experiments use the same BERT architecture within a BERTScore-based evaluation framework. We hold the architecture constant to isolate the effects of representation regularization on the learned embeddings and their alignment with human judgments, excluding architectural differences as a potential confounding factor. The training objective is the only experimental component that changes across models, according to the applied regularization method. We train the BERT encoder on the Microsoft Research Paraphrase Corpus (MRPC) using different embedding regularization techniques. The architecture and training configuration remain consistent across experiments, while the training objective varies according to the applied regularization method. This controlled setup allows us to examine how different regularization strategies influence the resulting representations and their effectiveness for downstream BERTScore-based evaluation. Following training, the baseline and regularized BERT encoders generate contextualized token embeddings, which are used to compute BERTScore between text pairs. We then evaluate the alignment of the resulting scores with human judgments on the two benchmarks. For a consistent comparison across the datasets, we focus on relevance and coherence, the two evaluation criteria considered in both benchmarks. We also calculate an overall evaluation score as the mean of the relevance and coherence scores, providing a combined measure for comparison.

\begin{figure}[hbt!]
    \centering
    \subfloat[Relevance]{%
        \includegraphics[width=0.9\textwidth]{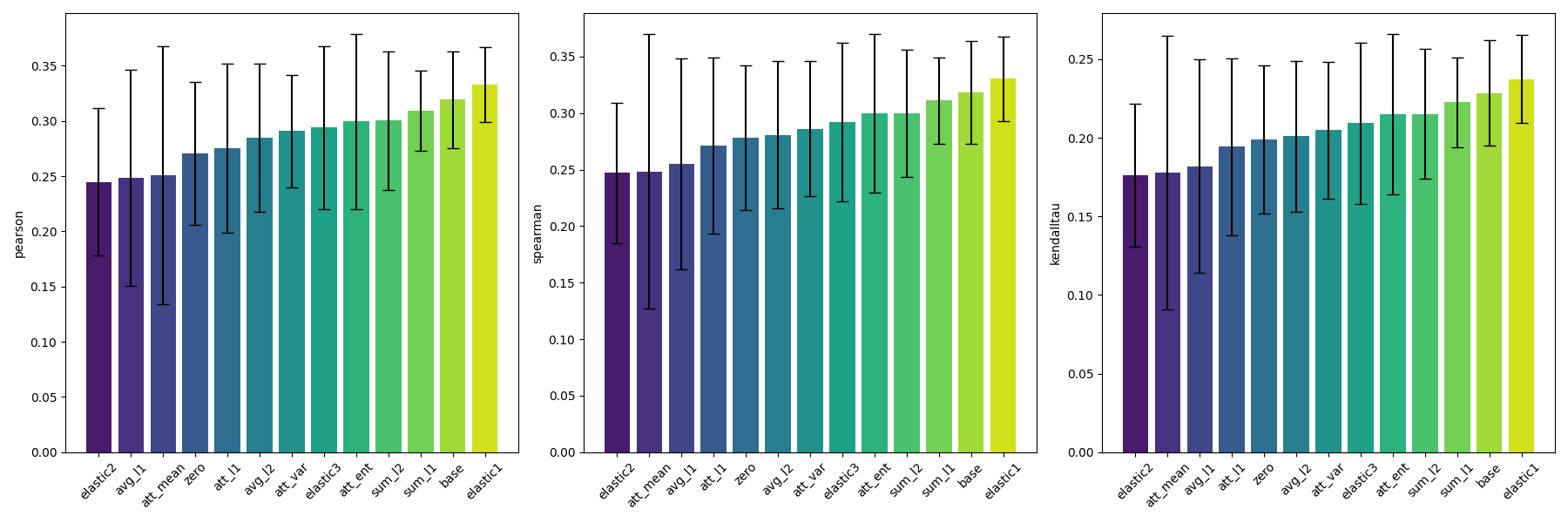}
        \label{fig:fig_sum_rel}
    } 

    \subfloat[Coherence]{%
     \includegraphics[width=0.9\textwidth]{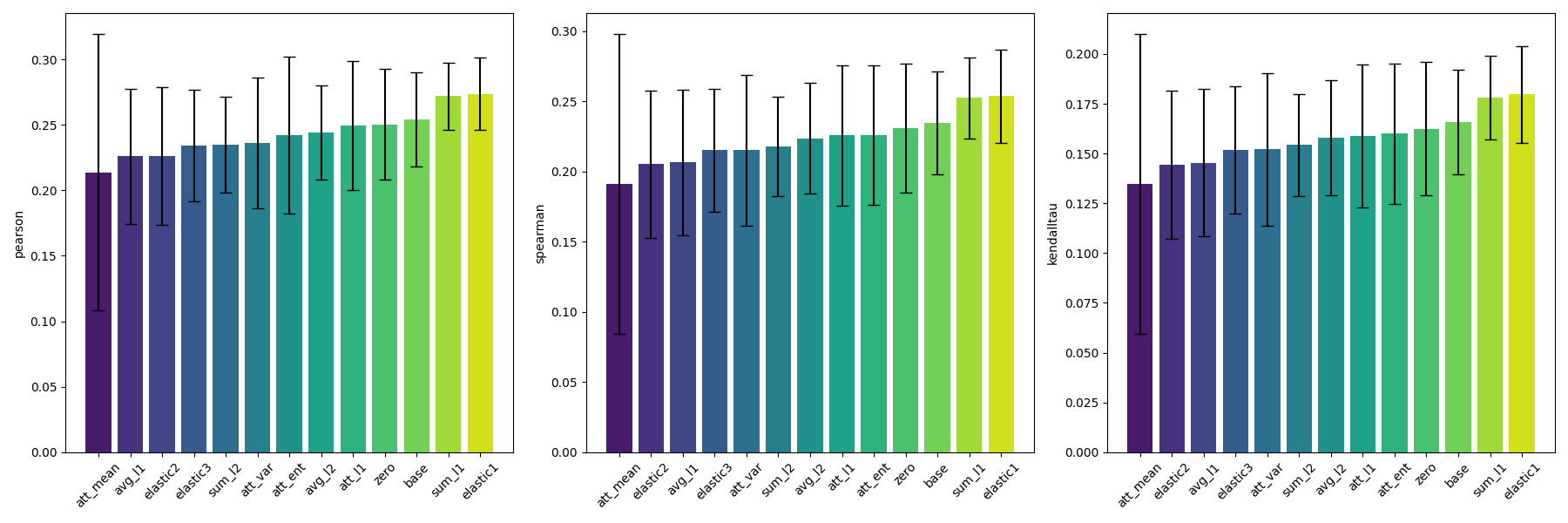}
        \label{fig:fig_sum_coh}
    } 

    \subfloat[Overall]{%
     \includegraphics[width=0.9\textwidth]{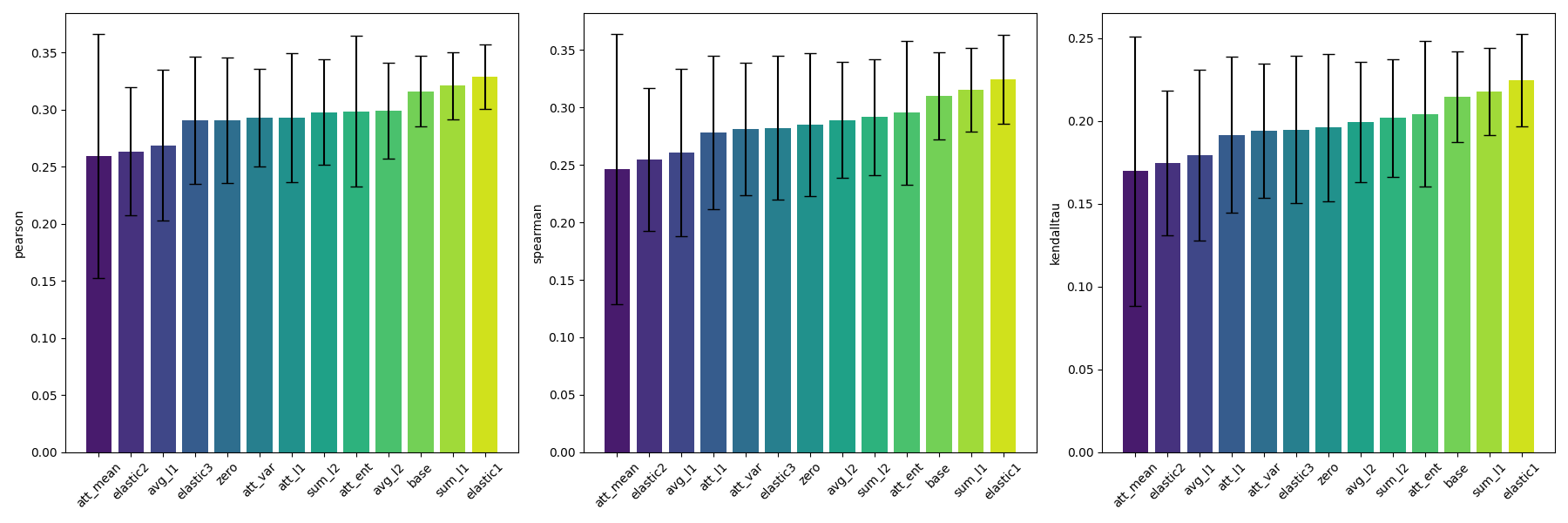}
        
    } 
    \caption{Average correlations on the SummEval dataset over 10 independent runs. BERTScore is used as the baseline in all comparisons and is shown in red.}
    \label{fig:fig_sum_cor}
\end{figure}

\begin{figure}[htbp]
    \centering
    \subfloat[Relevance]{%
        \includegraphics[width=0.9\textwidth]{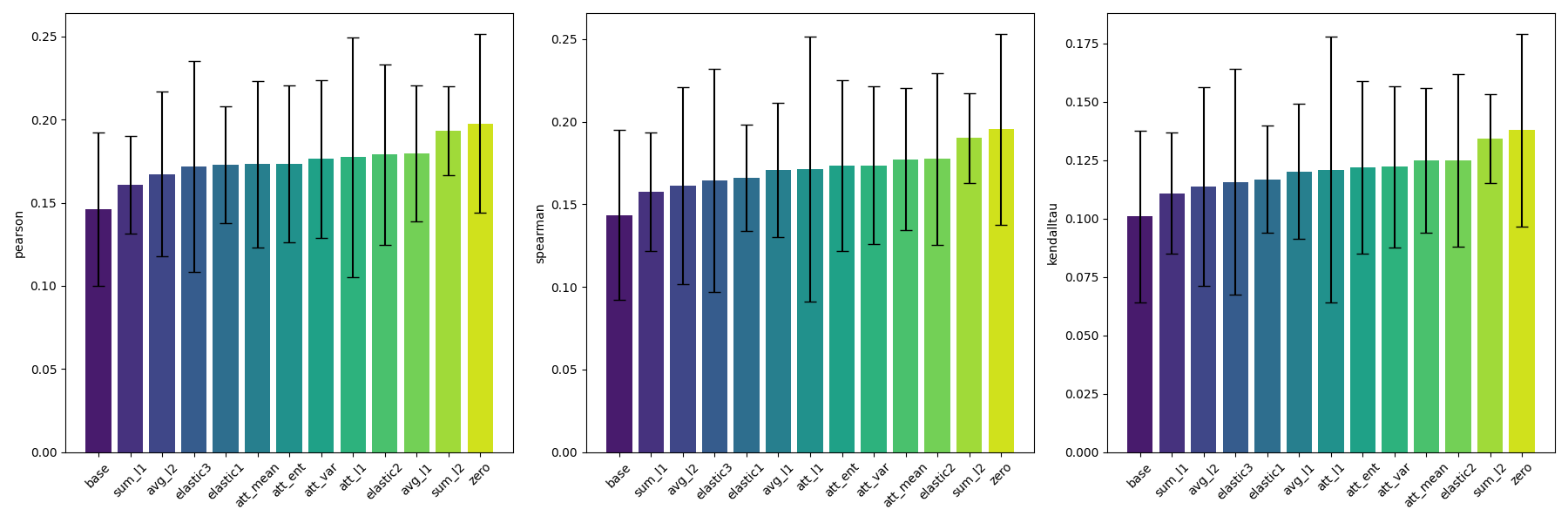}
        \label{fig:fig_han_rel}
    }\par\vspace{1em} 
    \subfloat[Coherence]{%
         \includegraphics[width=0.9\textwidth]{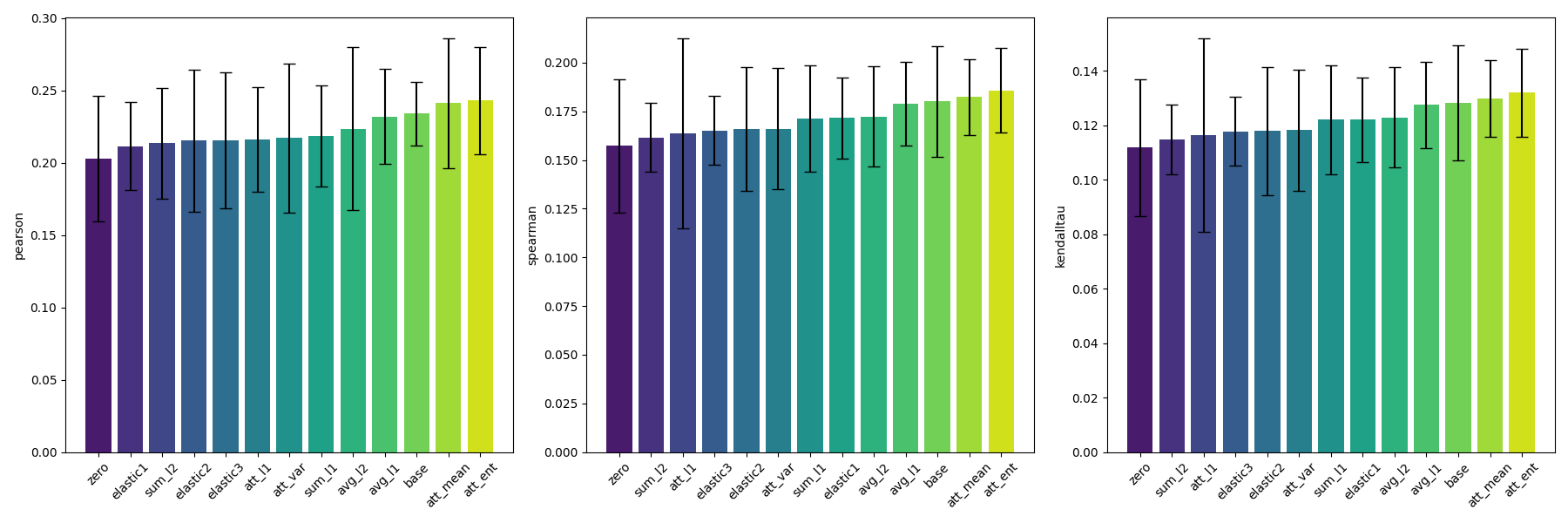}
        \label{fig:fig_han_coh}
    }

    \subfloat[Overall]{%
         \includegraphics[width=0.9\textwidth]{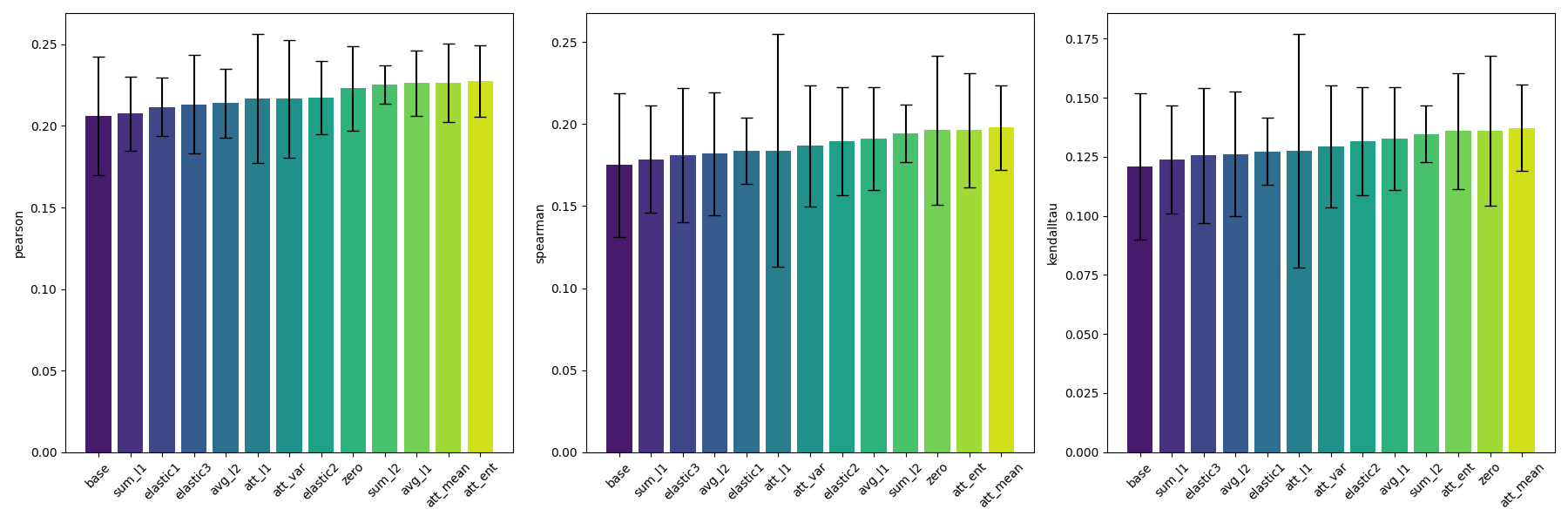}
        \label{fig:fig_han_ov}
    }
    \caption{verage correlations on the HANNA dataset over 10 independent runs. BERTScore is used as the baseline in all comparisons and is shown in red}
    \label{fig:fig_han_cor}
\end{figure}

\textbf{Correlation with human judgments}
Figures~\ref{fig:fig_sum_cor} and~\ref{fig:fig_han_cor} present the correlations between the scores produced by each method and human judgments for the coherence and relevance dimensions on the two datasets of SummEval and HANNA, respectively. We report three correlation measures, Pearson, Spearman, and Kendall's $\tau$, to capture linear association, rank-order agreement, and ordinal association, respectively. For each dimension, we additionally report the mean correlation across the three correlation measures, providing an aggregate view of the alignment between each method and human judgments.
To account for variability introduced during model training, we repeat the mean correlation over 10 independent runs. This repeated evaluation provides a more robust comparison by reducing the influence of variation arising from individual training runs. In each run, a separate BERT model is trained and subsequently used to compute BERTScore for the summaries in SummEval. The resulting BERTScore values are then correlated with the corresponding human judgments.  

The correlation results reveal that the effectiveness of representation regularization depends on both the text-generation task and the evaluation criterion. On SummEval, the sparsity-oriented methods
SumL1 (Eq.\eqref{suml1} and Elastic1 (Eq.\eqref{elastic1} achieve consistently strong correlations across relevance, coherence, and overall quality. This suggests that selective embedding representations may be beneficial for
reference-based summarization, where generated summaries are expected to preserve the central semantic information of their source documents. In contrast, the results on HANNA show a more
criterion-dependent pattern. AttMean (Eq. \eqref{attmean}) and AttEnt (Eq. \eqref{attent}) achieve the strongest correlations for coherence and overall quality, whereas Zero (Eq.\eqref{zero}) and SumL2 (Eq.\eqref{suml2} perform best for relevance. An interesting commonality between these methods is that neither explicitly promotes sparse representations. This observation suggests that promoting sparse
representations is not necessarily beneficial for relevance evaluation in story generation. Instead, retaining less sparsity-constrained representations may support better alignment with human assessments of relevance. This difference may reflect the distinct characteristics of story generation, where a short prompt provides the context for a substantially longer generated text. Evaluating such outputs involves aspects of quality that extend beyond semantic similarity to the input. The strong performance of attention-oriented methods for coherence and overall quality may indicate that regulating attention statistics influences representational properties relevant to these evaluation criteria.

A notable finding is the reversal in the relative performance of several regularization methods across SummEval and HANNA. On SummEval, SumL1 (Eq. \eqref{suml1}) and Elastic1 (Eq. \eqref{elastic1}) consistently achieve the highest correlations with human judgments across relevance, coherence, and overall evaluation. However, these methods perform poorly on HANNA: SumL1 (Eq.\eqref{suml1}) is among the lowest-performing methods for relevance and overall evaluation, while Elastic1 (Eq. \eqref{elastic1}) is among the lowest for coherence and overall evaluation. Conversely, AttMean (Eq. \eqref{attmean}) and elastic2 (Eq. \eqref{elastic1}), which appear among the lowest-performing methods on SummEval, perform strongly on HANNA. AttMean achieves high correlations for coherence and overall evaluation, while AttEnt (Eq.\eqref{attent}) also performs strongly on these criteria. For HANNA relevance, SumL2 (Eq.\eqref{suml2}) and Zero (Eq.\eqref{zero}) achieve the highest correlations. This reversal suggests that the effectiveness of representation regularization depends on the characteristics of the text-generation task and the evaluation criterion. One possible explanation is that summarization and story generation involve different semantic relationships. Summarization requires identifying and preserving salient information from a source document, potentially benefiting from regularization strategies that encourage more selective representations. In contrast, story generation involves evaluating a longer, more elaborated text against a shorter prompt. Relevance and coherence may therefore depend on a broader range of semantic relationships.

\textbf{Training performance and computational efficiency}
Table~\ref{tab:acc_loss} summarizes the training loss, accuracy, and training time for the baseline BERT encoder and the models trained on the
MRPC dataset under different representation regularization conditions.
Each row is reported as the mean and standard deviation across
10 independent training runs. 

The results show that all regularized models achieve lower mean training times than the baseline. AttMean (Eq.\eqref{attmean} achieves the lowest mean training time, corresponding to a reduction of approximately 2.9\% relative to the baseline. Its smaller standard deviation also indicates lower variability in execution time across the ten runs. Tables~\ref{tab:summeval_results} and~\ref{tab:hanna_results}
report precision, recall, and F-score for the evaluated
regularization conditions on SummEval and HANNA, respectively. Precision reflects the extent to which the generated text is semantically supported by the reference, whereas recall measures how much of the reference content is captured by the generated text. F1 combines both measures into a single score. AttMean also achieves consistently high precision, recall, and F1 scores across both HANNA and SummEval.

Regarding optimization, AvgL2 (Eq.\eqref{avgl2}) achieves the lowest training loss, the method producing the lowest loss does not necessarily achieve the strongest correlation with human judgments in the subsequent BERTScore evaluation. This distinction is important because the objective of the study is not simply to minimize the training loss, but to examine how regularization affects the resulting contextualized representations and their usefulness for text evaluation.
Overall, optimization performance show relatively small differences in training loss and accuracy across the regularization conditions. The results reveal differences in the relative performance of the regularization methods across datasets. These measures provide complementary perspectives on the similarity between generated and reference texts. 

On SummEval (Table~\ref{tab:summeval_results}), AvgL1 (Eq. \eqref{avgl1}) achieves the highest precision, recall, and F1, followed by AttMean (Eq. \eqref{attmean}) and AvgL2 (Eq. \eqref{avgl2}). This indicates that these methods produce strong token-level semantic matching between summaries and their corresponding source documents. Interestingly, this ranking differs from the correlation analysis, where SumL1 (Eq. \eqref{suml1}) and Elastic1 (Eq. \eqref{elastic1}) achieve the strongest alignment with human judgments. This difference suggests that the aspects captured by BERTScore precision, recall, and F1—namely, token-level semantic matching—do not necessarily correspond to the criteria humans rely on when judging the overall quality of generated text. In other words, stronger token-level semantic matching does not necessarily indicate better perceived quality or greater alignment with human judgments.

On HANNA (Table~\ref{tab:hanna_results}), AttMean and AttEnt achieve the strongest BERTScore performance, followed by SumL1, AvgL2, and Elastic1. AttMean is particularly noteworthy because it performs strongly in both the BERTScore component analysis and the correlation analysis, achieving the highest P, R, and F1 as well as the strongest overall and coherence correlations. This provides evidence of its effectiveness for evaluating prompt-based story generation.

\begin{table*}[htbp]
\centering
\caption{Mean performance for training Bert using different methods on MRPC dataset over 10 iterations}
\label{tab:training_results}
\begin{tabular}{lccccccc}
\toprule

\cmidrule(lr){2-4} \cmidrule(lr){5-7}
& Loss & Accuracy  & Time \\
\midrule

Attention Entropy & 0.36 (0.02) & 0.85 (0.01) & 172.68 (3.21) \\
Attention L1 & 0.37 (0.03) & 0.85 (0.01)  &  171.91 (2.27) \\
Attention mean & 0.37 (0.02) & 0.85 (0.02) &  \textbf{171.74 (2.37)} \\
Attention var & 0.37 (0.02) & 0.84 (0.01) &  172.08 (2.34) \\
Avg L1 & \textbf{0.35 (0.02)} & 0.85 (0.02) & 172.71 (1.195) \\
Avg L2 & 0.36 (0.03) & 0.85 (0.02) & 171.93(1.196) \\
Base & \textit{0.36 (0.01)} & \textit{0.85 (0.01)} & \textit{176.92 (9.59)} \\
Elastic Net 1 & 0.36 (0.01) & 0.85 (0.01) &  171.93 (1.195) \\
Elastic Net 2 & 0.36 (0.02) & 0.85 (0.01) &  172.38 (2.30) \\
Elastic Net 3 & 0.36 (0.02) & 0.85 (0.01) &  172.95 (3.355) \\
sum L1 & 0.37 (0.02) & 0.84 (0.01) & 171.88 (2.48)\\
sum L2 & 0.36 (0.02) & 0.85 (0.01)  & 173.14 (3.20)  \\
Zero Net & 0.36 (0.03) & 0.84 (0.02) &  174.73(7.91) \\

\bottomrule
\end{tabular}
\label{tab:acc_loss}

\end{table*}

\begin{table*}[htbp]
\centering
\caption{Mean performance of BertScore using different methods on SummEval dataset over 10 iterations}
\label{tab:summeval_results}
\begin{tabular}{lccccccc}
\toprule
\cmidrule(lr){2-4} \cmidrule(lr){5-7}
 & P  & R   & F \\
\midrule
Attention Entropy & 0.76 (0.08) & 0.79 (0.07) & 0.77 (0.07)  \\
Attention L1  & 0.75 (0.11) & 0.78 (0.11) & 0.76 (0.11) \\

Attention Mean  & \textbf{0.77 (0.14)} & \textbf{0.80 (0.12)} & \textbf{0.78 (0.13)} \\
Attention Var & 0.74 (0.08) & 0.77 (0.06) & 0.76 (0.07)\\

Avg L1 & \textbf{0.78 (0.08)} & \textbf{0.80 (0.07)} & \textbf{0.79 (0.07)} \\
Avg L2  & 0.77 (0.12) & 0.80 (0.11) & 0.79 (0.11) \\
Base   & \textit{0.73 (0.07)} & \textit{0.76 (0.05)} & \textit{0.74 (0.06)}   \\
Elastic Net 1    & 0.75 (0.07) & 0.77 (0.05) & 0.76 (0.06)  \\
Elastic Net 2 & 0.76 (0.07) & 0.79 (0.06) & 0.77 (0.07)   \\
Elastic Net 3  & 0.76 (0.10) & 0.79 (0.08) & 0.77 (0.09)  \\
Sum L1  & 0.75 (0.09) & 0.78 (0.08) & 0.77 (0.08) \\
Sum L2  & 0.74 (0.04) & 0.76 (0.03) & 0.75 (0.03) \\
Zero Net   & 0.75 (0.10) & 0.78 (0.08) & 0.77 (0.08) \\
\bottomrule
\end{tabular}
\label{tab:sumfpr}

\end{table*}

\begin{table*}[htbp]
\centering
\caption{Mean performance of BertScore using different methods on Hanna dataset over 10 iterations}
\label{tab:hanna_results}
\begin{tabular}{lccccccc}
\toprule
\cmidrule(lr){2-4} \cmidrule(lr){5-7} 
 & P  & R   & F \\
\midrule
Attention Entropy  & 0.60 (0.08) & 0.68 (0.07) & 0.63 (0.07)  \\
Attention L1  & 0.62 (0.11)  & 0.70 (0.11) & 0.66 (0.11)  \\

Attention mean & \textbf{0.65 (0.14)} & \textbf{0.72 (0.12)} & \textbf{0.68 (0.13)} \\
Attention var  & 0.60 (0.08) & 0.68 (0.06) & 0.63 (0.07)\\

Avg L1  & 0.60 (0.08) &  0.67 (0.07) &  0.63 (0.07) \\
Avg L2 & 0.62 (0.12) &  0.71 (0.11) & 0.65 (0.11) \\
Base  & \textit{0.60 (0.07)} &  \textit{0.68 (0.05)} & \textit{0.63 (0.06)}   \\
Elastic Net 1  &  0.63 (0.07) & 0.70 (0.05) & 0.66 (0.06)  \\
Elastic Net 2  & 0.61 (0.07) & 0.68 (0.06) & 0.64 (0.07)  \\
Elastic Net 3   & 0.62 (0.10) & 0.69 (0.08) & 0.65 (0.09)  \\
Sum L1  & 0.63 (0.09) & 0.70 (0.08) & 0.66 (0.08)  \\
Sum L2   &  0.59 (0.04) & 0.67 (0.03) & 0.63 (0.03) \\
Net Zero  & 0.60 (0.10) & 0.68 (0.08) & 0.64 (0.08) \\
\bottomrule
\end{tabular}
\label{tab:hanfpr}

\end{table*}

\begin{figure}[htbp]
\centering

\subfloat[SummEval]{
   
        \includegraphics[width=\textwidth]{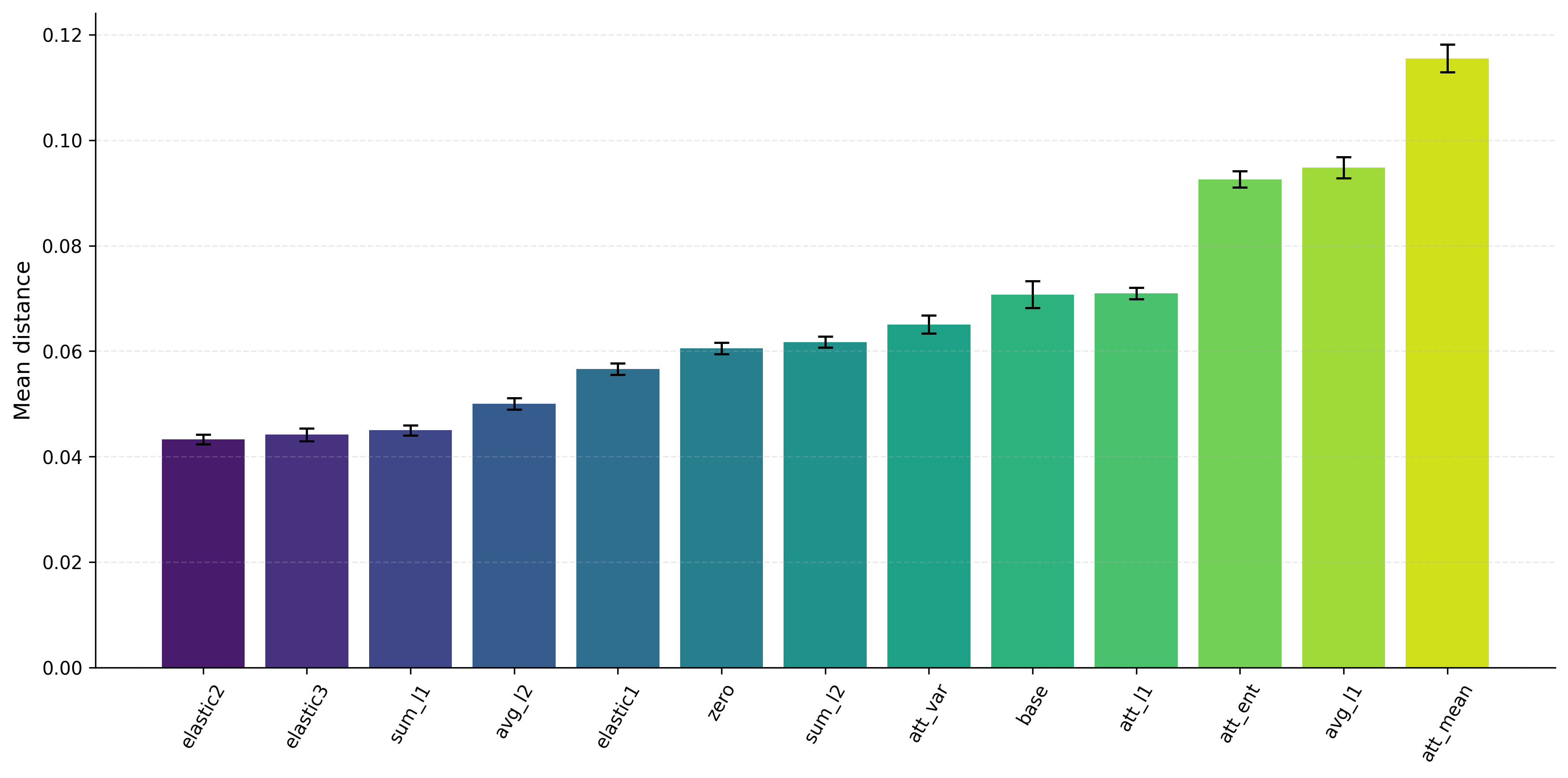}}
\vspace{0.5em}
\subfloat[Hanna]{
        \centering
        \includegraphics[width=\textwidth]{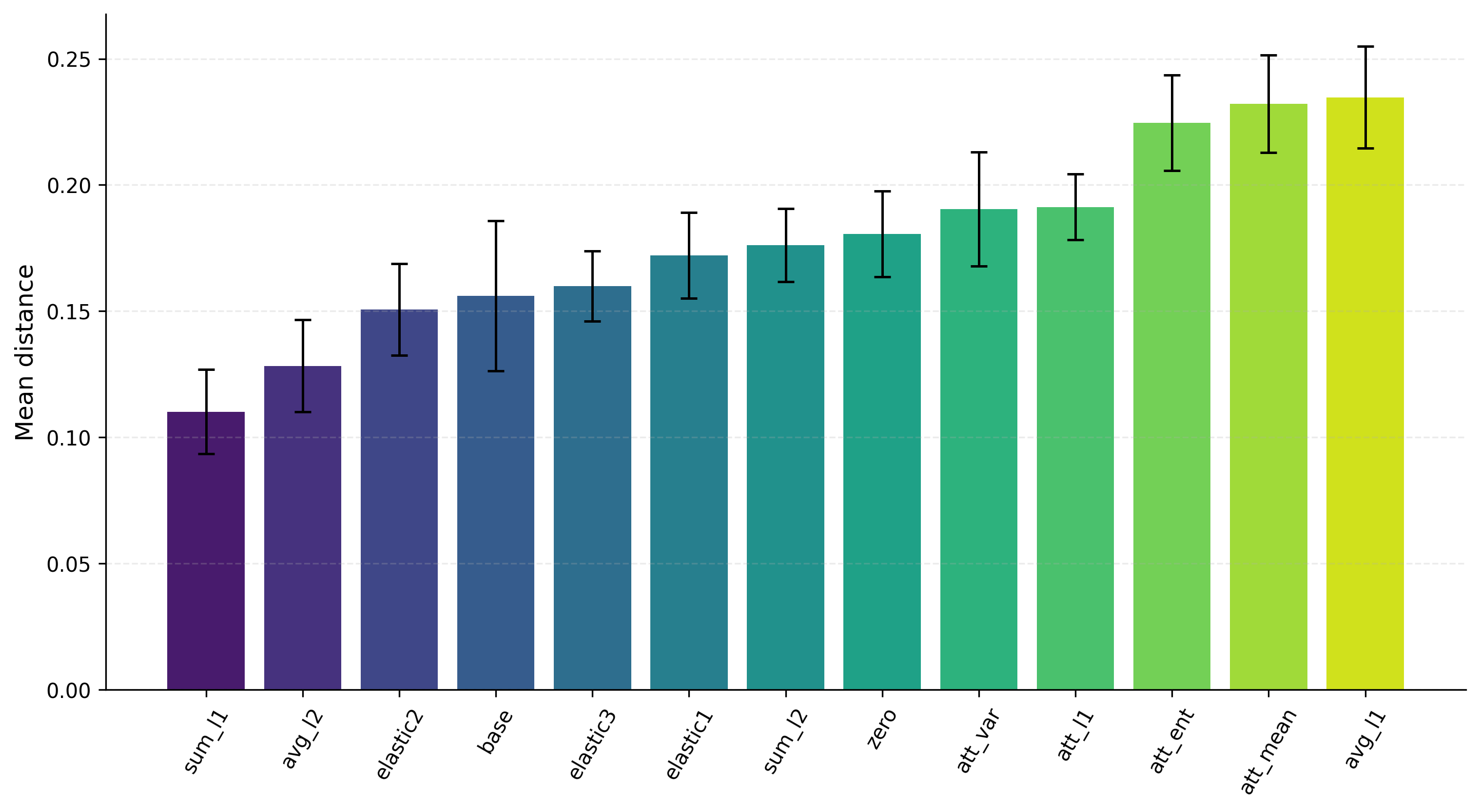}}
    \caption{Mean distance between Question and answers of pairs with high score. The lower distance a more compact and efficient representation.}
    \label{fig:bars_dist}
\end{figure}

\textbf{Relationship between embedding distance and human-judgment alignment}
Figure~\ref{fig:bars_dist} provides a complementary analysis of the learned representations by examining the cosine distances between paired text embeddings. For this analysis, we selected text pairs with human ratings above 4.5 to focus on examples receiving consistently high-quality judgments. We then calculated the cosine distance between the embeddings of each pair and ordered the bars in the figure according to their mean cosine distances. This analysis allows us to compare how different regularization strategies represent text pairs that are rated highly by human evaluators. For SummEval, the results reveal a relationship between lower embedding distances and stronger correlations with human judgments. SumL1 (Eq. \eqref{suml1}) and Elastic1 (Eq. \eqref{elastic1}) produce some of the lowest mean cosine distances while also achieving the strongest correlations across relevance, coherence, and overall evaluation. In contrast, AttMean (Eq. \eqref{attmean}) and AvgL1 (Eq. \eqref{avgl1}) exhibit relatively high cosine distances and weaker correlation performance. 

The mean cosine-distance rankings exhibit broadly similar patterns across SummEval and HANNA. In both datasets, methods such as SumL1 (Eq.\eqref{suml1}), AvgL2 (Eq.\eqref{avgl2}), and Elastic2 (Eq.\eqref{elastic1}) produce relatively low distances, whereas AttMean (Eq.\eqref{attmean}), AttEnt (Eq.\eqref{attent}), and AvgL1 (Eq.\eqref{avgl1}) tend to produce higher distances. However, these similarities do not exhibit consistent patterns across the two datasets which are corresponding to two different tasks, in relation to their correlations with human judgments. On SummEval, lower distances are generally associated with stronger correlations. As illustrated in Figure ~\ref{fig:fig_embed}, the representations learned using SumL1 and Elastic1 place corresponding source documents and summaries closer together than the baseline representations. This suggests that these regularization methods improve the representation of relationships between source documents and their corresponding summaries, which is consistent with their stronger alignment with human judgments. On HANNA, this relationship is less evident: SumL1 produces the lowest mean distance but has relatively weak correlations for relevance and overall quality, whereas AttMean and AttEnt achieve strong correlations for coherence and overall quality despite their higher distances.  This difference may reflect the distinct evaluation settings. In summarization, the source document and its summary are expected to preserve substantial semantic overlap. In story generation, however, the generated story is much longer than its prompt, and a low distance between their representations is not necessarily an appropriate objective. These results suggest that embedding proximity alone is insufficient to explain human-judgment alignment and that its relevance depends on the text-generation task.

\begin{figure}[htbp]
\centering
    \subfloat[SummEval]{

        \includegraphics[width=\textwidth]{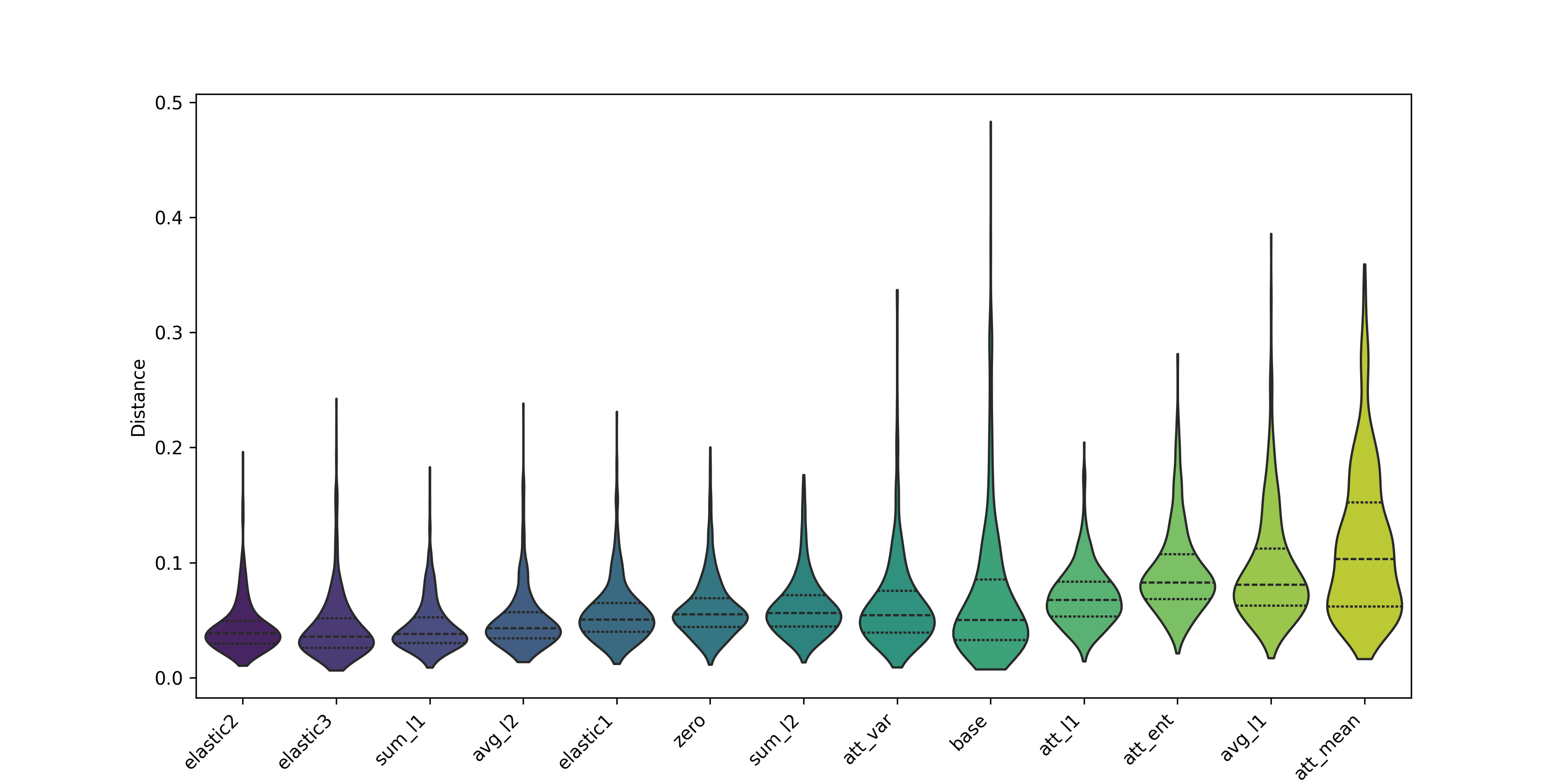}
       }
\vspace{0.5em}
    \subfloat[Hanna]{
        \includegraphics[width=\textwidth]{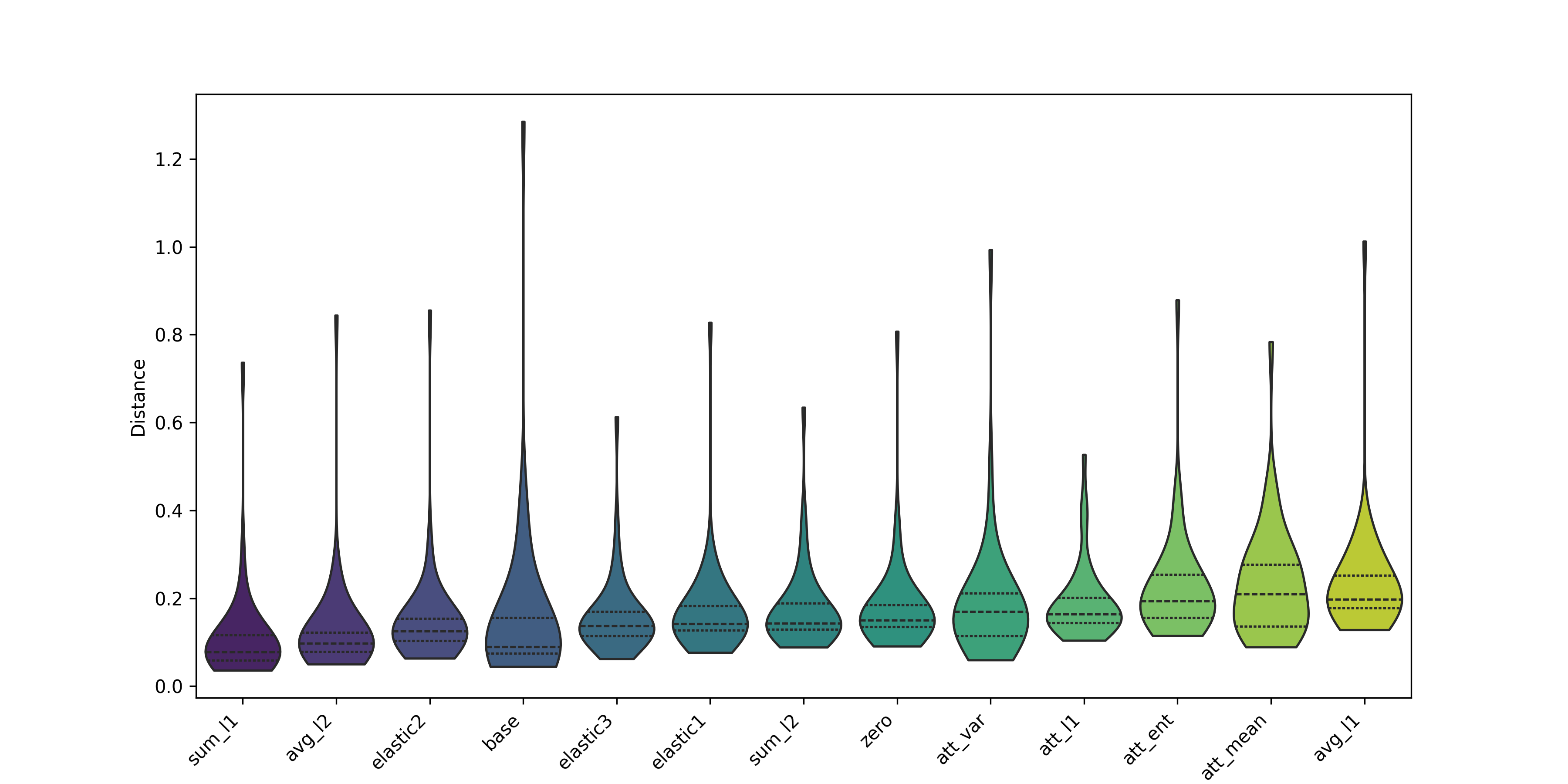}
        }
    \caption{Violon plots for the distribution of the cosine distances between related article-summary pairs.}
    \label{fig:fig_viol}
\end{figure}

Figure~\ref{fig:fig_viol} presents the corresponding distributions of distances in the same order as Figure~\ref{fig:bars_dist} using violin plots. The violin plots provide a view of the distribution of cosine distances help examining how different regularization methods affect the distribution of distances between paired text embeddings. More compact distributions indicate greater consistency and lower variability in the distances among related pairs. These visualizations highlight how regularization influences the geometry and variability of the resulting embedding spaces. Across both datasets, the violin plots reveal a consistent distinction in the distributional characteristics of the learned embedding spaces. AttMean, AvgL1, AttEnt, attL1 and the baseline exhibit higher distances and more extended distributions, indicating greater variability in cosine distances across text pairs. In contrast, SumL1, AvgL2, SumL2, Elastic1, Elastic2, Elastic3, and Zero generally produce more compact distributions, suggesting more consistent distances among text pairs. These findings suggest that attention-based regularization tends to produce greater separation and variability in the representations of highly rated text pairs, whereas magnitude- and sparsity-oriented regularization tends to produce more consistent embedding similarities. Thus, even when human judgments indicate similarly high text quality, different regularization strategies can produce substantially different representation geometries. The similarity of these patterns across SummEval and HANNA indicates that different regularization strategies induce characteristic distributional properties that are not limited to a particular evaluation dataset. However, the degree of compactness does not necessarily correspond to stronger correlations with human judgments, suggesting that the distributional structure of embedding distances and human-judgment alignment capture related but distinct aspects of representation quality.  For SummEval, the embeddings associated with stronger correlations with human judgments tend to produce smaller and more concentrated distances, suggesting that semantically related items are more tightly grouped in the corresponding regularized embedding spaces. In contrast, the pattern is different for HANNA, where regularization methods producing more extended and variable distance distributions, particularly attention-based methods, tend to achieve stronger correlations with human judgments particularly for coherence and overall evaluation. This pattern provides further evidence that certain regularization strategies can produce representations that better capture semantic relationships between related texts for a specific task. 

\begin{figure}[htbp]
    \centering

    \subfloat[Base]{
        \includegraphics[width=0.30\linewidth]{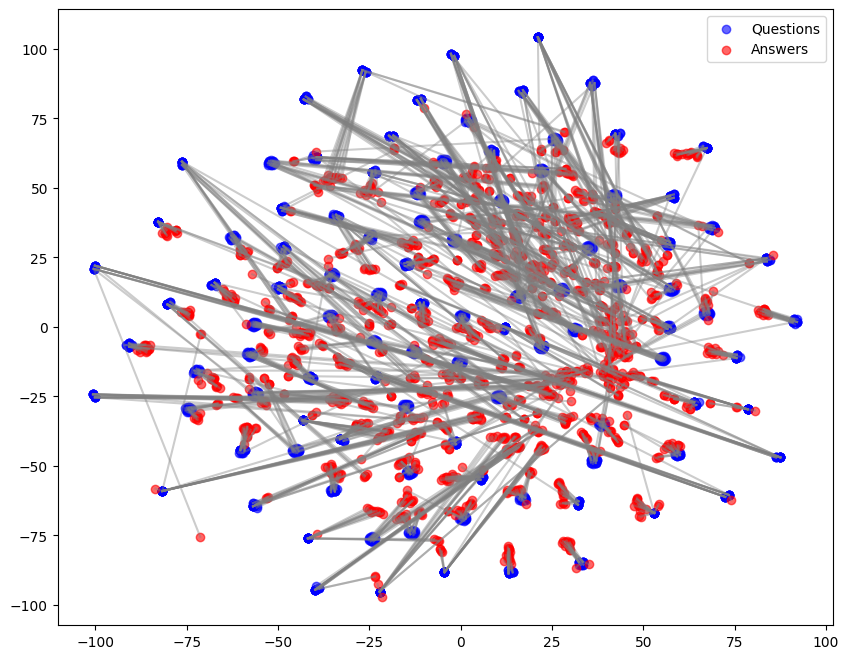}
    }
    \hfill
    \subfloat[Sum-L1]{
        \includegraphics[width=0.30\linewidth]{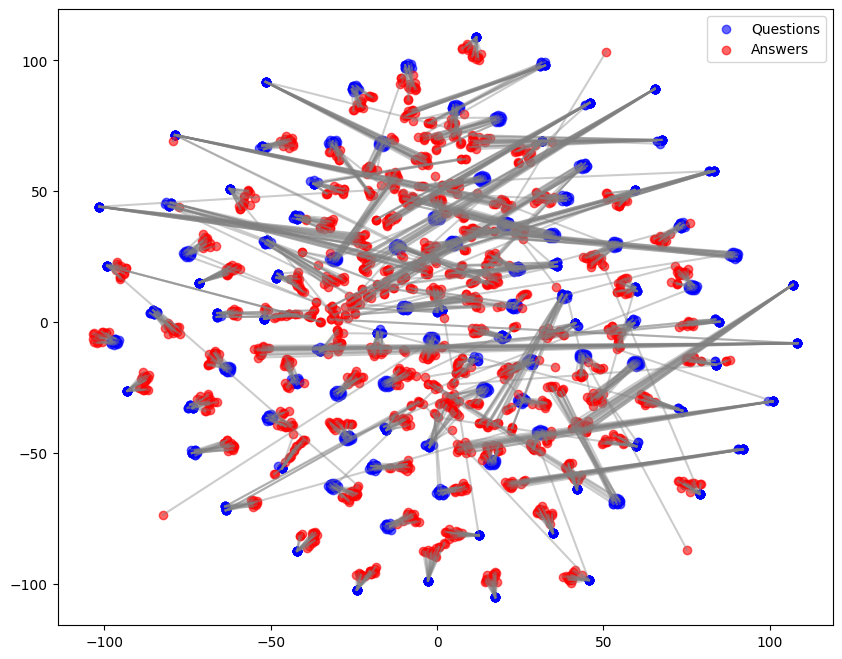}
    }
    \hfill
    \subfloat[Elastic 1]{
        \includegraphics[width=0.30\linewidth]{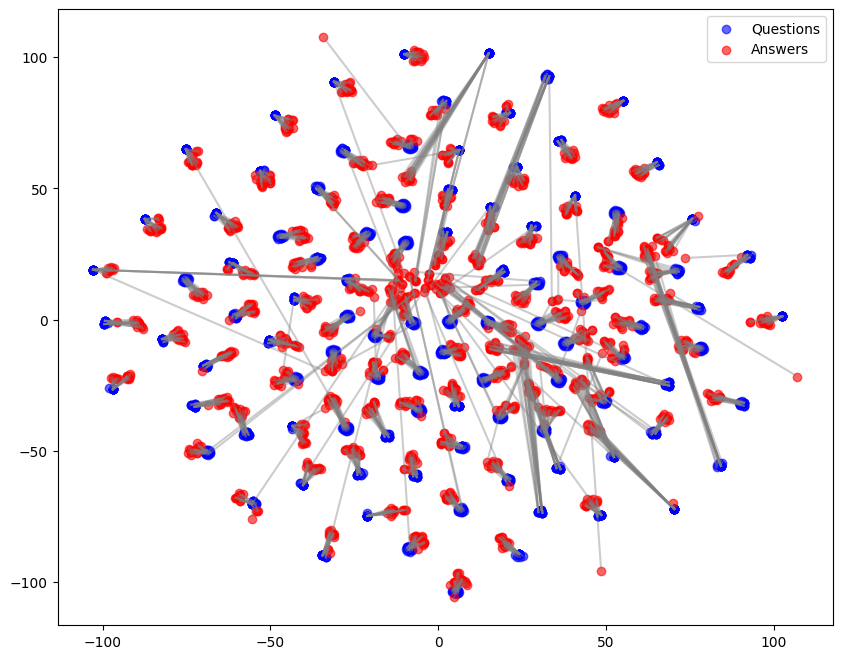}
    }

  \caption{t-SNE visualization of the embedding space. The gray links represent the association between article-summary pairs. }
\end{figure}\label{fig:fig_embed}

An important observation is that the effectiveness of representation
regularization varies across text-generation tasks. For summarization task,
sparsity-oriented methods, particularly SumL1 and Elastic1, achieve
consistently strong correlations with human judgments across
evaluation criteria. This pattern may suggest that selective
representations are beneficial when assessing summaries against
source documents, where identifying shared semantic information
is important. In contrast, attention-oriented methods, particularly AttMean and AttEnt, perform strongly in story generation, where the task involves generating a long narrative based on a given description or prompt. Their strongest results are observed for coherence and overall quality. This difference may reflect the distinct relationship between the input and generated text in
prompt-based story generation compared with reference-based
summarization. However, the observed results do not establish
the mechanisms underlying these differences. The findings suggest that the effectiveness of representation regularization depends on the text-generation task. For summarization, sparsity-oriented regularization appears to be most effective in improving alignment with human judgments. In contrast, for story generation, attention-based regularization tends to produce representations that are more closely aligned with human judgments, especially for coherence and overall quality. These results highlight the importance of considering task-specific requirements when selecting regularization strategies for embedding-based text evaluation, as no single approach consistently performs best across different generation tasks and evaluation criteria.

\section{Conclusion and future work}
This study investigated how training representation regularization affects BERTScore and its alignment with human judgments. We compared regularization strategies targeting embedding sparsity, embedding magnitude, and attention statistics, evaluating their effects on
a summarization task and story generation task across relevance, coherence, and overall quality. The results demonstrate that modifying representation properties during encoder training can influence the behavior of embedding-based evaluation metrics and their agreement with human assessments.

The findings reveal that the effectiveness of regularization for reference-based evaluation depends on the text-generation task. On SummEval, sparsity-oriented methods, particularly SumL1 and Elastic1, achieved
consistently strong correlations with human judgments across all three evaluation criteria. In contrast, attention-oriented methods, particularly AttMean and AttEnt, performed strongly on HANNA, especially for coherence and overall quality. These results indicate that no single regularization strategy consistently provides the strongest alignment across different evaluation settings. They may also suggest that the semantic representations underlying human judgments vary across tasks, potentially reflecting differences in how humans encode and relate concepts when evaluating summaries and generated stories.

Beyond correlations with human judgments, this study examined the effects of regularization from several complementary perspectives. We evaluated semantic similarity through BERTScore precision, recall,
and F1, and examined cosine similarity between the generated outputs and their corresponding references or prompts. We also analyzed the distribution of embedding-space distances, providing insight into how regularization changes the relationships between paired
texts. In addition, training loss, accuracy, and computational time were considered to assess the effects of regularization on model training. Taken together, these analyses show that representation
regularization influences multiple aspects of model behavior and that improvements in one measure do not necessarily correspond to stronger correlations with human judgments. 

An important limitation concerns the human judgments used for
evaluation. SummEval and HANNA rely on ratings collected from a limited number of annotators, whose backgrounds, experiences,
preferences, and subjective interpretations may influence their
assessments. Consequently, the reported correlations reflect agreement with the available human ratings and may not fully represent the diversity of judgments across a broader population.
Future studies could investigate this issue using larger and more
diverse groups of evaluators, alongside analyses of inter-annotator
agreement and individual differences in evaluation preferences.

Several directions remain for future work. Further investigation
of embedding distributions, attention patterns, and their
relationships with human judgments could help explain the
differences observed across regularization strategies and evaluation
tasks. Additional representation properties and learning objectives, including information-content-based approaches, could also be
explored to investigate whether preserving or emphasizing different aspects of semantic information improves the alignment of embedding-based metrics with human assessments. Evaluating these approaches across additional datasets, domains, and evaluation
criteria would further help establish the robustness of the findings.

Overall, this study highlights the importance of considering representation properties when developing embedding-based text evaluation metrics. The findings demonstrate that training-time regularization can influence both the behavior of these metrics and their alignment with human judgments. However, its effectiveness is task-dependent: sparsity-oriented regularization appears more effective for summarization, whereas attention-based regularization shows stronger alignment for story generation. These differences suggest that the representation properties associated with human judgments vary across generation tasks, highlighting the importance of considering task characteristics, complexity, and the nature of the evaluation process when designing effective representations for reference-based text evaluation.
\bibliographystyle{plain}  
\bibliography{refs} 

\end{document}